\documentclass[10pt,twocolumn,letterpaper]{article}
\usepackage[pagenumbers]{cvpr}
\usepackage{cuted}
\usepackage{caption}
\usepackage{needspace}
\usepackage{placeins}
\AtBeginEnvironment{thebibliography}{\interlinepenalty=10000\relax}
\usepackage{microtype}
\usepackage{multirow}
\usepackage{tabularx}
\usepackage{array}
\usepackage{balance}
\usepackage{stfloats}
\ifdefined\pdfcompresslevel\pdfcompresslevel=9\fi

\definecolor{paperblue}{rgb}{0.12,0.35,0.52}
\usepackage[breaklinks,colorlinks,allcolors=paperblue]{hyperref}
\hypersetup{pdftitle={STREAM-Nav: Two-Stage Route-Guided Generation of Whole-Body Motion for Humanoid Navigation in Dynamic Crowds},pdfsubject={Humanoid navigation in dynamic crowds}}
\title{STREAM-Nav: Two-Stage Route-Guided Generation of Whole-Body Motion \\ for Humanoid Navigation in Dynamic Crowds}
\author{%
  Tianyu~Zhang\textsuperscript{1,2}\quad Zhiyuan~Ma\textsuperscript{3}\quad Yinghao~Li\textsuperscript{4}\quad Zhuohao~Li\textsuperscript{4,2}\\[1pt]
  Jieliang~Zhao\textsuperscript{1}\quad Qing~Zhang\textsuperscript{4}\quad Wei-Shi~Zheng\textsuperscript{4}\\[5pt]
  {\normalsize \textsuperscript{1}Beijing Institute of Technology\qquad \textsuperscript{2}Shenzhen Loop Area Institute}\\
  {\normalsize \textsuperscript{3}Shenzhen University\qquad \textsuperscript{4}Sun Yat-sen University}
}
\hypersetup{pdfauthor={Tianyu Zhang, Zhiyuan Ma, Yinghao Li, Zhuohao Li, Jieliang Zhao, Qing Zhang, Wei-Shi Zheng}}

\begin{document}
\makeatletter
\apptocmd{\@maketitle}{%
  \begingroup
  \centering
  \includegraphics[width=0.8\textwidth]{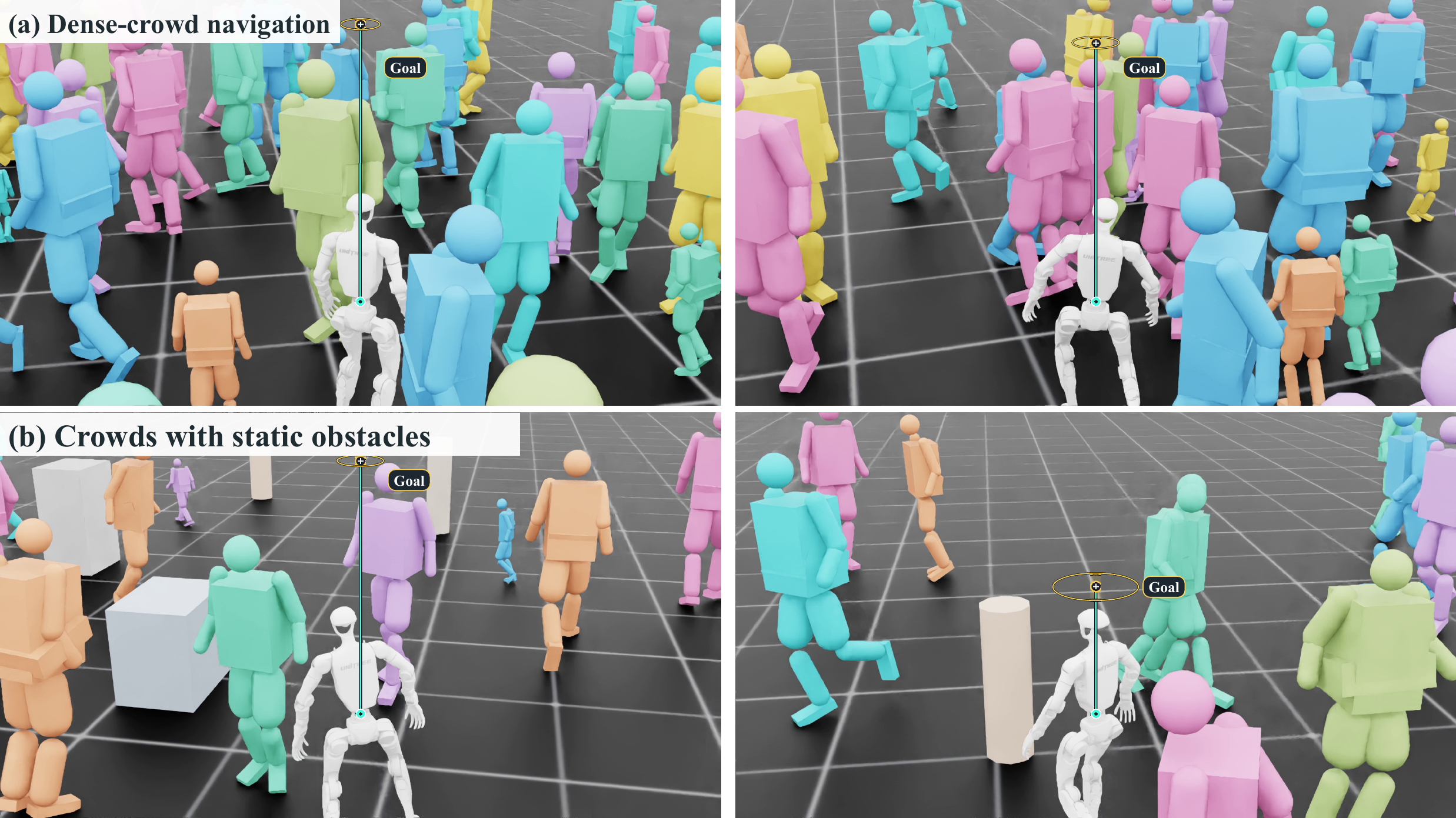}\par
  \captionsetup{hypcap=false}
  \captionof{figure}{\textbf{Humanoid navigation in dense crowds.} Recorded simulation frames show STREAM-Nav performing (a) dense-crowd navigation and (b) navigation among moving pedestrians and static obstacles.}
  \label{fig:teaser}
  \endgroup
  \vspace{16pt}%
}{}{\PackageError{STREAM-Nav}{Could not attach the teaser to the title}{}}
\makeatother
\maketitle

\begin{abstract}
Humanoid navigation in dynamic crowds requires coordinating route choice and passage timing with whole-body motion. A clear path for the robot's base can still bring its arms or torso into contact with pedestrians. Base routes and velocity commands leave joint configurations unspecified, yet planning full-body motion over a long horizon substantially increases computational cost. We propose \textbf{STREAM-Nav}, a two-stage conditional flow framework that uses long-horizon routes to guide short-horizon whole-body motion generation. The Coarse stage proposes routes paired with whole-body references. Conditioned on each proposed route, the Guided stage generates a new route and its corresponding motion reference. We train the generator on geometrically screened closed-loop trajectories and refine it through reinforcement learning in physics simulation. For scenes with static obstacles, a Coarse-stage static-geometry adapter (CSA) adjusts route proposals, and the selector accounts for obstacle clearance. In simulations with reactive pedestrians, STREAM-Nav completes 118 of 120 crowd-navigation tasks across five independent training seeds and reduces mean robot--pedestrian contact events by 50.8\% relative to AGILE+ORCA. We also deploy STREAM-Nav on a Unitree G1 using onboard LiDAR in dynamic crowds with and without static obstacles.
\end{abstract}

\section{Introduction}
\label{sec:introduction}

Humanoid robots moving through crowded shared spaces must coordinate their whole-body motion with the movement of nearby pedestrians. To reach a goal, a robot must choose a path through the crowd, decide when to pass through moving gaps, and execute the required joint movements while maintaining balance. Even when the planned base path is clear, body orientation, limb configuration, and tracking errors affect whether other parts of the robot come into contact with pedestrians. Crowd navigation therefore requires planning not only where and when the robot moves, but also how its entire body moves along the route.

Hierarchical navigation systems guide locomotion through base trajectories, footstep plans, or velocity commands. Bipedal social-navigation methods account for locomotion constraints when planning footsteps~\cite{shamsah2024szn} or selecting walking speeds and headings~\cite{zhu2025emobipednav}. Trackers such as SONIC~\cite{luo2026sonic} can execute whole-body motion references. However, these high-level commands leave the joint configurations for passage unspecified at the navigation level. To pass through a moving gap, for example, a robot must time its entry and coordinate its torso rotation and arm motion with nearby pedestrians. Long-horizon whole-body planning substantially increases computation by requiring high-dimensional joint predictions at every time step. Short motion sequences alone lack the longer-term context needed to anticipate openings in the crowd.

We introduce STREAM-Nav (two-\textbf{st}age \textbf{r}out\textbf{e}-guided gener\textbf{a}tion of whole-body \textbf{m}otion for navigation).
Our framework uses conditional flow matching~\cite{lipman2022flow} in two stages. The \textit{Coarse} generator proposes diverse route--motion pairs. Conditioned on each proposed route, the \textit{Guided} generator produces a new route and its corresponding whole-body motion reference. Paired supervision comes from a closed-loop pipeline combining route guidance, candidate generation, geometric screening, and physical execution. Drawing on ReinFlow's stochastic sampling approach~\cite{zhang2026reinflow}, we fine-tune the Coarse generator through reinforcement learning. Task returns from physics simulation account for navigation progress, contact, stability, and efficiency. At each replanning step, a geometric selector chooses a candidate, and the tracker executes a short prefix of its motion reference.

In STREAM-Nav, we use long-horizon routes to guide short-horizon whole-body motion generation, where these two temporal
scales serve distinct roles: long-horizon routes encode root position, body orientation, and passage timing, while short references specify joint positions, joint velocities, and body orientation for near-term execution. This gives the navigation layer explicit body configurations to screen for pedestrian clearance, including arm and torso motion that a base path leaves unspecified. Route conditioning coordinates these near-term movements with the intended passage and its timing, without requiring a dense joint trajectory over the full route horizon.
For scenes with pedestrians and static obstacles, we introduce a lightweight Coarse-stage static-geometry adapter (CSA). The adapter adjusts route proposals while the Coarse backbone and the entire Guided model remain frozen. Guided responds to obstacles through the adapted route.

In closed-loop physics simulation with reactive pedestrians, STREAM-Nav reaches 118 of 120 crowd-navigation goals (98.3\%) across five independent training seeds and reduces mean human-contact events by 50.8\% relative to AGILE+ORCA, the command-based baseline with the fewest human contacts. It also reaches all 50 mixed crowd--obstacle goals without falling. We further deploy STREAM-Nav on a physical Unitree G1 humanoid using onboard LiDAR observations in both dynamic crowds and mixed crowd--obstacle scenes.

\Needspace{4\baselineskip}
\mbox{Our contributions are:}
\begin{itemize}
    \item We introduce a two-stage conditional flow framework that uses long-horizon routes to guide short-horizon whole-body generation, coupling passage decisions with the required body configurations. Geometrically screened closed-loop supervision and reinforcement learning train this coupling from reference trajectories and physical task returns.
    \item We develop CSA to incorporate obstacle constraints into route proposals while keeping both pretrained generators frozen. Combined with obstacle-aware selection, it supports whole-body navigation among moving pedestrians and static obstacles.
    \item Evaluations across five independent training seeds demonstrate reduced contacts and high task completion. Structured interactions illustrate body-aware passage choices, complemented by LiDAR-based Unitree G1 deployments in dynamic crowds and mixed crowd--obstacle scenes.
\end{itemize}

\section{Related Work}
\label{sec:related_work}

\subsection{Navigation in Dynamic Crowds}
\label{sec:related_crowd}
Classical crowd navigation models interaction dynamics through social forces~\cite{helbing1995socialforce} or reciprocal velocity obstacles~\cite{vandenberg2011orca}. Learning-based methods estimate time-to-goal values~\cite{chen2017cadrl} and model pedestrian interactions with attention, graphs, or recurrent networks~\cite{chen2019sarl,chen2020rgl,liu2021dsrnn}. DR-MPC combines model predictive control with model-free reinforcement learning~\cite{han2025dr}, while SFM-NMPC embeds social-force pedestrian dynamics within nonlinear MPC~\cite{trepella2026sfmnmpc}. SICNav embeds an ORCA pedestrian model in bilevel MPC to plan robot motion and predict crowd responses~\cite{samavi2024sicnav}. Complementary strategies steer robots by following compliant pedestrian leaders or aligning with crowd flows~\cite{liao2025peopleasplanner,zhu2026hicrowd}. When extended to bipedal platforms, methods incorporate social reachable sets~\cite{shamsah2024szn} or account for tracking effects within reduced-order locomotion models~\cite{zhu2025emobipednav}. However, existing systems predominantly treat the robot as a 2D planar base or a simplified rigid cylinder, leaving limb clearance and upper-body orientation unaddressed. In contrast, STREAM-Nav introduces explicit whole-body joint references into crowd navigation, coordinating articulated body postures and pass-through timing with route-level spatial guidance.

\subsection{Humanoid Motion Generation and Tracking}
\label{sec:related_motion}
Physics-based character and humanoid control relies on task-driven imitation~\cite{peng2018deepmimic}, adversarial motion priors~\cite{peng2021amp}, and reusable skill embeddings~\cite{peng2022ase}. Recent advances scale imitation to robust fall recovery~\cite{luo2023phc}, real-time whole-body teleoperation~\cite{he2024h2o}, and physical human--object interaction via teacher distillation~\cite{xu2025intermimic}, with tracking frameworks such as SONIC~\cite{luo2026sonic} providing versatile low-level execution interfaces. TANGO~\cite{li2026tango} generates whole-body joint actions from language and egocentric RGB for navigation in cluttered indoor environments. STREAM-Nav addresses reactive crowds, where pedestrian motion affects body clearance and passage timing. It conditions short-horizon whole-body motion generation on long-horizon, time-parameterized routes to coordinate joint configurations with route choice and passage timing.

\subsection{Generative Policies and Reinforcement Learning}
\label{sec:related_generative}
Diffusion and flow matching models have gained prominence in trajectory synthesis~\cite{janner2022diffuser,lipman2022flow}, visuomotor action generation~\cite{chi2025diffusion}, and physics-projected character animation~\cite{yuan2023physdiff}. In mobile robotics, generative policies forecast visual futures~\cite{bar2025nwm}, predict navigation trajectories from human walking data~\cite{wang2026egonav}, or generate socially compliant crowd paths~\cite{singha2026crowdfm}. FLUX~\cite{gong2026flux} uses rectified flow and static-to-dynamic learning for navigation across robot embodiments. These trajectory-based policies produce navigation paths without explicit joint-motion references. STREAM-Nav instead pairs long-horizon routes with short-horizon whole-body references and uses proposed routes to guide a second stage of route--motion generation. Beyond supervised learning, diffusion policy gradients~\cite{ren2025dppo} and stochastic flow-chain likelihoods~\cite{zhang2026reinflow} enable reinforcement learning to optimize generative policies for task objectives. Whereas Crowd-FM~\cite{singha2026crowdfm} learns a scoring model for candidate selection, STREAM-Nav uses reinforcement learning to optimize candidate-set generation using task returns from closed-loop physics simulation.

\begin{figure*}[t]
\centering
\includegraphics[width=\textwidth]{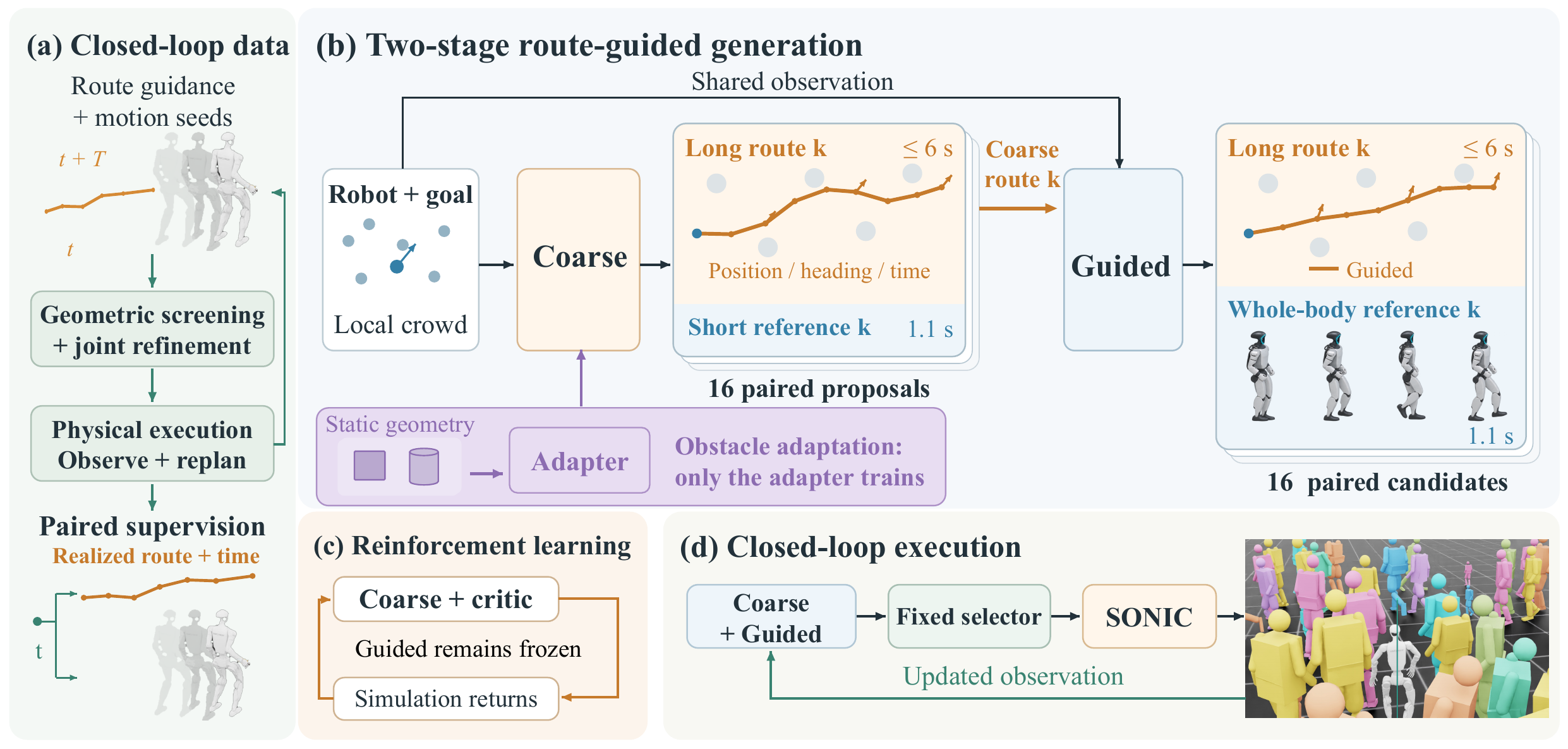}
\caption{\textbf{STREAM-Nav framework.} (a) Screened closed-loop rollouts pair submitted whole-body references with routes realized through physical execution. (b) Coarse generates 16 pairs of long routes and short whole-body references; each long route conditions one new Guided pair. CSA conditions Coarse on static geometry while both pretrained generators remain frozen. (c) Reinforcement learning updates Coarse and the critic using closed-loop simulation and task rewards, while Guided remains frozen. (d) Selection and tracking form a closed loop: simulation uses 0.2\,s reference prefixes, while hardware uses asynchronous reference handoffs.}
\label{fig:framework}
\end{figure*}

\section{Method}
\label{sec:method}

STREAM-Nav addresses humanoid navigation by coupling where and when to pass with how the whole body moves through the available space (\cref{fig:framework}). Our central idea is to use long-horizon routes to guide near-term whole-body motion, preserving navigation context without generating detailed joint trajectories over the entire route horizon. We realize this idea through two-stage conditional generation, with CSA incorporating obstacle constraints into route proposals.

\subsection{Task Formulation and Overview}
\label{sec:representation}

The robot must reach its goal efficiently while maintaining balance and limiting contact with reactive pedestrians. A frozen Env-HRI model updates pedestrian velocities based on interactions with surrounding pedestrians and the robot's executed motion. In simulation, the policy receives current robot and crowd states, without future pedestrian trajectories or candidate-specific simulator queries. On hardware, separate LiDAR encoders replace pedestrian-derived environment tokens with features from three aligned scans (Supp.~\ref{sec:supp_hardware}).

The robot observation $s_t\in\mathbb{R}^{203}$ stacks three recent proprioceptive states (joint kinematics and base dynamics) with the planar unit goal direction (Supp.~S1.1). The local crowd is represented by masked tokens $P_t\in\mathbb{R}^{64\times11}$ capturing relative kinematics, bounding geometries, and short-horizon risk features of nearby and priority pedestrians. With the validity mask $m_t^P$, the complete observation is $o_t=(s_t,P_t,m_t^P)$.

Given $o_t$, STREAM-Nav generates candidate pairs $y_t=(a_t,\ell_t)$ comprising a short-horizon whole-body reference $a_t$ and a long-horizon time-parameterized route $\ell_t$.

\subsection{Closed-Loop Data Generation}
\label{sec:teacher_data}

Training examples pair observations with selected whole-body references and subsequently realized routes, obtained through candidate generation, geometric screening, and closed-loop physical execution.

\paragraph{Candidate generation and geometric screening.}
The data-generation pipeline constructs candidate motions from route-guided commands and motion seeds. Forward kinematics provides articulated body configurations for self-collision and crowd-clearance screening. A subset of candidates is further refined via local joint-residual optimization before final admission.

\paragraph{Closed-loop execution and paired target admission.}
During data collection, frozen SONIC~\cite{luo2026sonic} executes a 0.2\,s reference prefix in PhysX before replanning. Admitted episodes reach the goal without falling and satisfy the contact-force criterion. At each valid time $t$, we pair the references subsequently submitted over 1.1\,s with the root and center-of-mass path realized by the same rollout. Both targets span subsequent replanning decisions, linking submitted references to realized route timing (Fig.~\ref{fig:timescales}(a)).

\subsection{Route-Guided Whole-Body Generation}
\label{sec:generation}
\label{sec:learning}

We jointly generate long-horizon routes and short-horizon whole-body references, then use each proposed route to guide the generation of a new route--motion pair.

\paragraph{Paired route and motion representations.}
At decision time $t$, the output $y_t=(a_t,\ell_t)\in\mathbb{R}^{976}$ comprises a short-horizon whole-body reference and a long-horizon navigation route:
\begin{equation}
\begin{aligned}
a_t&=\{(q_j^{\mathrm{ref}},\dot q_j^{\mathrm{ref}},r_j^{6D})\}_{j=0}^{11}
\in\mathbb{R}^{12\times64},\\
\ell_t&=\{(p_j^{\mathrm{CoM}},p_j^{\mathrm{root}},r_j^{6D},\delta_j)\}_{j=1}^{16}
\in\mathbb{R}^{16\times13}.
\end{aligned}
\end{equation}
The short reference specifies joint positions, joint velocities, and root orientation relative to the current orientation over 12 frames at 0.1\,s intervals. The long route has 16 nodes sampled by planar arc length within the next 6\,s and 3\,m of travel, with unavailable targets masked. Nodes retain root and center-of-mass positions, body orientation, and timestamps. These timestamps preserve passage timing across nonuniform temporal intervals. The route guides where and when to move; the short reference specifies near-term articulation.

\begin{figure}[!ht]
\centering
\includegraphics[width=\columnwidth]{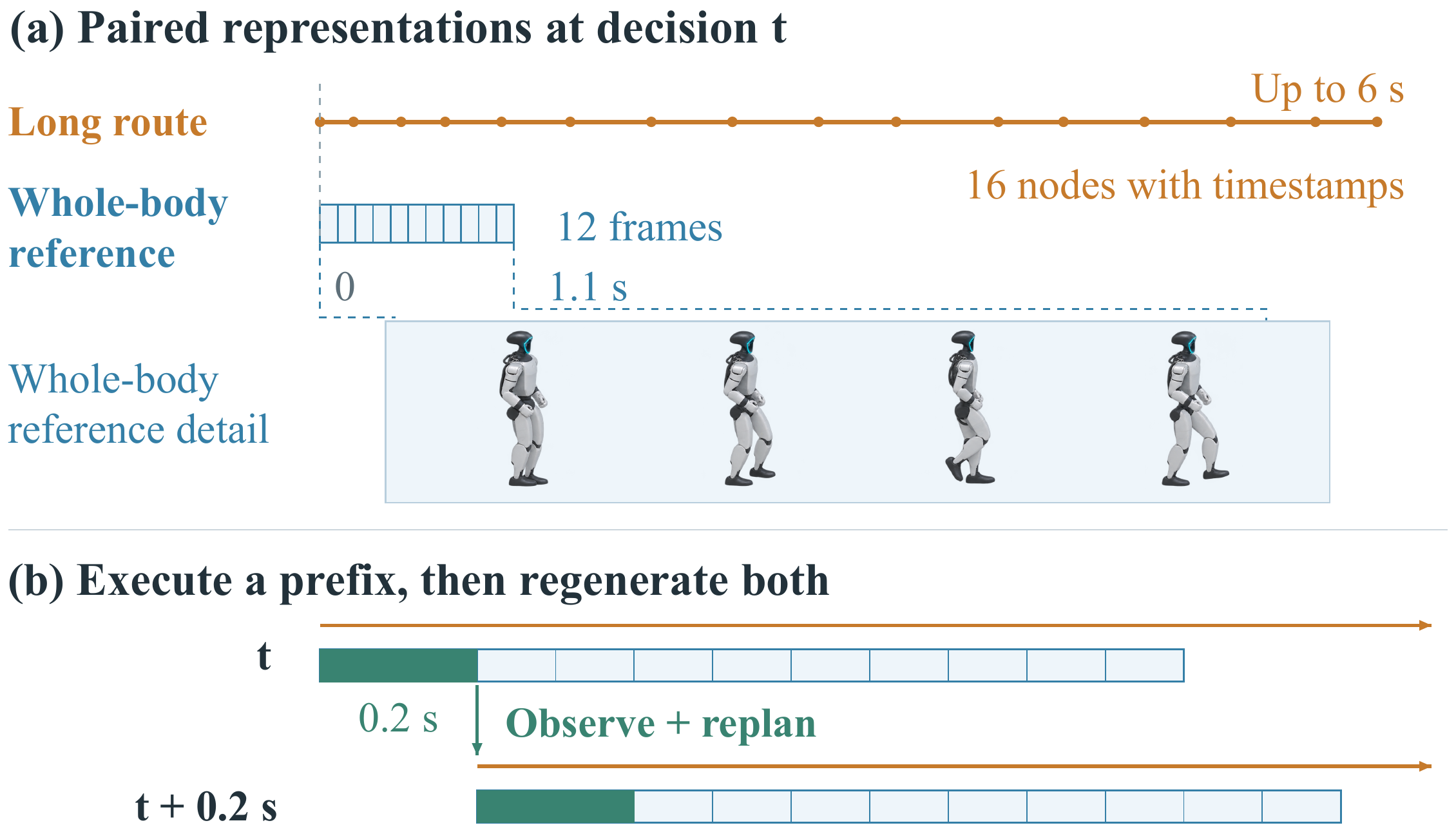}
\caption{\textbf{Route and whole-body reference horizons.} (a) A timestamped route spanning up to 6\,s is paired with a 1.1\,s whole-body reference. (b) In simulation, a 0.2\,s prefix (green) precedes regeneration of the route and whole-body reference. Orange: route; blue: whole-body reference.}
\label{fig:timescales}
\end{figure}

\paragraph{Two-stage route-conditioned generation.}
For each candidate $k$, a Coarse generator first produces a complete route--motion pair from the current observation and a noise sample. A Guided generator then produces a new complete route--motion pair conditioned on the observation and the corresponding Coarse route:
\begin{equation}
y_k^c=\mathcal{G}_c(o_t,\epsilon_{k,c}),\qquad
y_k^g=\mathcal{G}_g(o_t,\ell_k^c,\epsilon_{k,g}).
\end{equation}
Both stages output complete pairs: Guided generates a new route and whole-body reference conditioned on $\ell_k^c$. We sample $K=16$ paired candidates and pass the Guided outputs to the fixed selector.

\paragraph{Conditional flow learning.}
Both generators parameterize continuous vector fields via conditional flow matching~\cite{lipman2022flow}, constructing straight probability paths between noise and data distributions for efficient sampling with few integration steps. Specifically, both generators predict the normalized endpoint $\hat{\bar y}=f_\theta(x_\tau,\tau,c)$ from $x_\tau=(1-\tau)\epsilon+\tau\bar y$, where $\epsilon\sim\mathcal{N}(0,I)$ and $\tau\sim\mathcal{U}[0,1]$. The condition is $c=o_t$ for Coarse and $c=(o_t,\ell^c)$ for Guided. The predicted endpoint defines the sampling vector field
\begin{equation}
v_\theta(x_\tau,\tau,c)=
\frac{f_\theta(x_\tau,\tau,c)-x_\tau}{\max(1-\tau,10^{-3})}.
\label{eq:flowfield}
\end{equation}
Each stage is sampled using 12 Euler steps.

For prediction error $e=\hat{\bar y}-\bar y$ and route-validity mask $m$, Coarse minimizes the event-weighted mean of short-reference and route errors:
\begin{equation}
\mathcal L_{\mathrm{SL}}^c=
\left\langle \frac{\|e^{c,\mathrm{short}}\|_2^2}{768}
+\frac{\sum_d m_d(e_d^{c,\mathrm{long}})^2}{\max(\sum_d m_d,1)}\right\rangle_{w_{\mathrm{evt}}},
\end{equation}
where $\langle L_b\rangle_w=\sum_b w_bL_b/\sum_b w_b$ and $w_{\mathrm{evt}}\in[1,3]$ weights examples by crowd risk. We train Coarse, then freeze it while training Guided.

Guided emphasizes early reference frames and matches joint-position increments:
\begin{equation}
\mathcal L_{\mathrm{SL}}^g=
\left\langle L_{\mathrm{short}}^g
+L_{\mathrm{route}}(e^g,m)+0.3L_{\mathrm{inc}}\right\rangle_{w_{\mathrm{evt}}}.
\end{equation}
Here, $L_{\mathrm{route}}$ is the masked route error above, $L_{\mathrm{short}}^g$ averages framewise errors with weights $(2,2,1,\ldots,1)$, and $L_{\mathrm{inc}}$ matches denormalized joint-position increments using per-joint scales (Supp.~S1.2). With probability 0.5, a perturbed recorded route replaces the conditioning route. Both generators start from random initialization.

\paragraph{Reinforcement Learning Fine-Tuning.}
After supervised initialization, we fine-tune the policy through reinforcement learning using returns from closed-loop physics simulation for goal completion, progress, contact avoidance, stability, and posture. RL updates only Coarse and the critic (Fig.~\ref{fig:framework}(c)); Guided, the noise network, and the selector remain fixed.

We formulate policy optimization over the joint stochastic sampling chains of the entire candidate set $Z_t = \{x_{0:\mathcal{T}}^{c,k}, x_{0:\mathcal{T}}^{g,k}\}_{k=1}^K$. The policy log probability sums transition log densities across both stages, all candidates, and all integration steps. Guided likelihoods are evaluated using the Coarse routes recorded during sampling. Using the joint sampling-chain likelihood of all candidates, RL updates the Coarse sampling policy with task returns from the selected candidate's physical execution.

We rescale return-to-go as $\tilde G_t=(G_t-100)/100$ and compute $A_t=\tilde G_t-V_{\phi_{\mathrm{fit}}}(o_t,c_t^V)$, with goal distance and remaining time as additional critic inputs. Advantages $\bar A_t$ standardized over the full collected batch and full-chain ratios $\rho_t=\pi_\theta(Z_t)/\pi_{\mathrm{beh}}(Z_t)$ define the clipped surrogate~\cite{schulman2017ppo}
\begin{equation}
\mathbb{E}_t\!\left[\min\!\left(
\rho_t\bar A_t,
\operatorname{clip}(\rho_t,1-\eta,1+\eta)\bar A_t
\right)\right]-1.0\mathcal{L}_{\mathrm{anchor}},
\label{eq:policyupdate}
\end{equation}
where $\eta=0.01$. The anchor averages endpoint squared errors against frozen supervised Coarse predictions. Seven-level backtracking requires full-batch empirical joint $k_3\leq0.005$; averaging dimensions and acceptance checks are detailed in Supp.~S1.3.

\paragraph{Candidate selection and receding-horizon execution.}
The fixed selector chooses $k^*=\mathcal{S}(\{y_k^g\}_{k=1}^{16},o_t)$ using goal progress, pedestrian clearance, and robot geometry. Pedestrian clearance compares the Guided planar root route against constant-velocity pedestrian forecasts over approximately 1.6\,s, modeling the robot base as a 0.45\,m disk. Forward-kinematics and self-collision checks evaluate the initial frames of the short whole-body reference.

The selected joint positions are interpolated and differentiated to obtain velocities. These references and the root orientation are passed to the tracker, while root and center-of-mass positions anchor the route frame. In simulation, a 0.2\,s prefix precedes replanning with physics paused (\cref{fig:timescales}(b)). Hardware uses asynchronous reference handoffs while tracking continues (Supp.~\ref{sec:supp_hardware}).

\begin{figure*}[t]
\centering
\includegraphics[width=\textwidth]{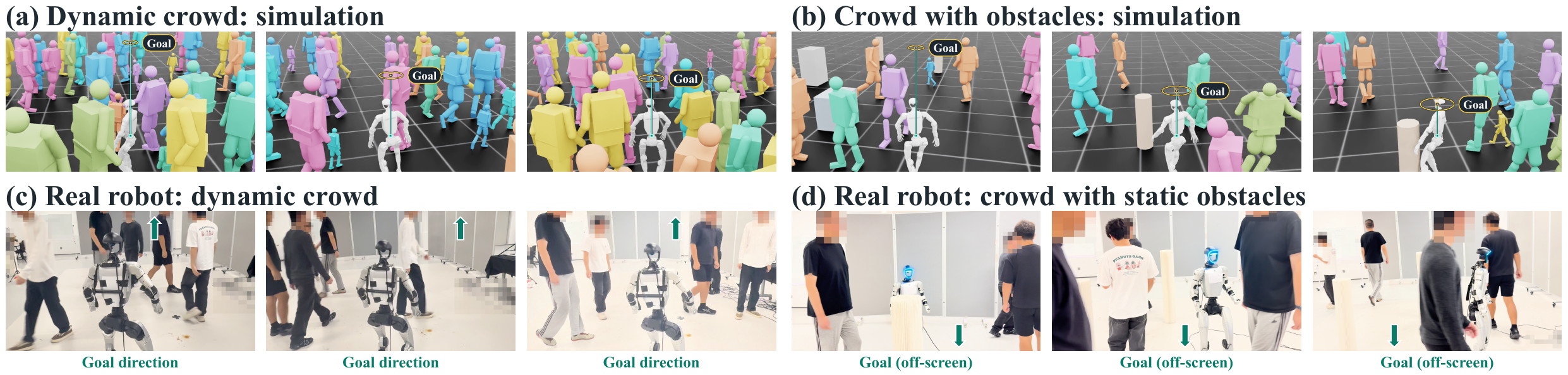}
\caption{\textbf{Simulation and real-robot navigation.} Chronological frames show dynamic crowds (a,c) and crowds with static obstacles (b,d), in simulation (top) and on a Unitree G1 (bottom). Green arrows mark schematic goal directions; off-screen goals are labeled.}
\label{fig:sim_real}
\end{figure*}

\subsection{Static-Geometry Adaptation}
\label{sec:static}

To incorporate static obstacles, we train only CSA while keeping the pretrained Coarse backbone and the entire Guided model frozen.

\paragraph{Bounded static conditioning.}
Given original condition $c$ and static obstacle tokens $O$, CSA introduces a bounded residual:
\begin{equation}
\tilde c=c+\Delta c,\qquad
\Delta c=0.1\tanh(g)\tanh(f(c,O)),
\end{equation}
where $g$ is a scalar initialized to zero. This initialization ensures exact preservation of the pretrained crowd prior, with each residual component bounded in $[-0.1, 0.1]$.

\paragraph{Route-based CSA training.}
We train CSA using long-route supervision, a route-clearance loss, and residual regularization:
\begin{equation}
L=\frac{1}{B}\sum_{b=1}^{B}w_b
\left(L_{\mathrm{route},b}+0.1L_{\mathrm{clear},b}\right)
+L_{\mathrm{res}}.
\label{eq:static_training}
\end{equation}
Here, $w_b$ denotes scene-balanced weights, $L_{\mathrm{route},b}$ is the masked route error, and $L_{\mathrm{clear},b}$ penalizes obstacle margins below 0.08\,m along the predicted root route. The regularizer $L_{\mathrm{res}}=\operatorname{mean}[(\Delta c)^2]$ constrains residual magnitude. Crucially, Guided receives no direct static obstacle input; obstacle awareness naturally propagates through the adapted Coarse route condition.

\paragraph{Obstacle-aware candidate selection.}
The selector evaluates static-obstacle clearance along the route and at sampled whole-body reference frames. Forward kinematics places the robot's link bounding boxes at sampled short-reference frames for comparison with box and cylindrical obstacles.

Denoting body and route margin deficits as $b_i$ and $r_j$, we compute an additional static obstacle cost:
\begin{equation}
C_{\mathrm{static}} = \lambda_{\max} \max_i b_i + \lambda_{\mathrm{body}} \frac{1}{|B|} \sum_i b_i + \lambda_{\mathrm{route}} \frac{1}{|R|} \sum_j r_j
\end{equation}

where $\lambda_{\max}=200$, $\lambda_{\mathrm{body}}=40$, and $\lambda_{\mathrm{route}}=30$. The maximum body-deficit term emphasizes the most severe sampled overlap, while the mean body and route terms penalize distributed margin deficits.

\section{Experiments}
\label{sec:experiments}

Our experiments investigate five core questions:
\textbf{(1)} Can STREAM-Nav safely traverse dense reactive crowds with fewer contacts while preserving high task completion?
\textbf{(2)} How do long-horizon route conditioning and reinforcement learning contribute to performance?
\textbf{(3)} Does CSA improve whole-body navigation in mixed crowd--obstacle scenes?
\textbf{(4)} Why does whole-body motion synthesis outperform conventional velocity commands in close pedestrian encounters?
\textbf{(5)} Can STREAM-Nav execute route-guided whole-body motion on a physical humanoid in dynamic crowds and mixed crowd--obstacle scenes?
We evaluate task completion, contact frequency, and traversal time. Deployment implementation and execution-consistency analyses are provided in the supplement.

\begin{table*}[!t]
\centering
\small
\setlength{\tabcolsep}{4pt}
\caption{Crowd navigation and ablations on 24 tasks. Trackers: AGILE (2026)~\cite{zhao2026agile} and SONIC (2026)~\cite{luo2026sonic}. The year column identifies planners. $\dagger$ denotes G1 adaptations (Supp.~\ref{sec:supp_baselines}). Baselines report one evaluation; learned variants report mean $\pm$ sample SD across five independent training seeds. Counts are per suite; contacts have peak force $\geq10$\,N. Times average each method's successful subset (counts in parentheses).}
\label{tab:crowd_results}
\begin{tabular}{@{}lcrrrr@{}}
\toprule
Method & \shortstack{Planner\\year} & \shortstack{Reached\,$\uparrow$\\out of 24} & Falls\,$\downarrow$ & \shortstack{Human contacts\,$\downarrow$\\per 24 tasks} & \shortstack{Completion time\,$\downarrow$\\s} \\
\midrule
AGILE+Linear & -- & 24/24 & 0 & 128 & 14.4 (24) \\
AGILE+ORCA~\cite{vandenberg2011orca} & 2011 & 22/24 & 0 & 59 & 38.5 (22) \\
AGILE+DR-MPC~\cite{han2025dr} & 2025 & 19/24 & 5 & 216 & 48.3 (19) \\
AGILE+People as Planner~\cite{liao2025peopleasplanner} & 2025 & 11/24 & 0 & 147 & 63.6 (11) \\
AGILE+Social Force~\cite{helbing1995socialforce} & 1995 & 22/24 & 2 & 75 & 38.5 (22) \\
SONIC+Linear & -- & 19/24 & 5 & 136 & 12.3 (19) \\
SONIC+ORCA~\cite{vandenberg2011orca} & 2011 & 15/24 & 6 & 257 & 25.9 (15) \\
SONIC+DR-MPC~\cite{han2025dr} & 2025 & 18/24 & 4 & 461 & 78.9 (18) \\
SONIC+People as Planner~\cite{liao2025peopleasplanner} & 2025 & 14/24 & 6 & 291 & 51.9 (14) \\
SONIC+Social Force~\cite{helbing1995socialforce} & 1995 & 22/24 & 2 & 121 & 31.4 (22) \\
SONIC+FLUX$^\dagger$~\cite{gong2026flux} & 2026 & 23/24 & 1 & 118 & 26.7 (23) \\
SONIC+SFM-NMPC$^\dagger$~\cite{trepella2026sfmnmpc} & 2026 & 5/24 & 3 & 473 & 25.7 (5) \\
\midrule
SL without route conditioning & -- & $22.6\pm0.9$ & $0.8\pm0.4$ & $44.8\pm11.2$ & $32.4\pm1.0$ \\
STREAM-Nav initialization (full SL) & -- & $23.4\pm0.9$ & $0.6\pm0.9$ & $33.2\pm9.2$ & $29.0\pm1.9$ \\
\textbf{STREAM-Nav (SL + RL)} & -- & $\mathbf{23.6\pm0.5}$ & $\mathbf{0.4\pm0.5}$ & $\mathbf{29.0\pm8.7}$ & $\mathbf{28.7\pm1.3}$ \\
\bottomrule
\end{tabular}
\end{table*}

\subsection{Experimental Setup}
\label{sec:exp_setup}

\paragraph{Environments and baselines.}
The evaluation arena spans $58.50\times34.79\,\mathrm{m}$ across 24 dynamic-crowd tasks (up to 1,200 pedestrians) and 10 mixed tasks with static obstacles (Supp.~S2.1). STREAM-Nav receives at most 64 local pedestrian tokens; tasks have a 120\,s limit. A frozen Env-HRI model induces reactive crowd responses. For the crowd suite, we benchmark against ten command-based systems pairing five planners (Linear, ORCA, DR-MPC, People as Planner, Social Force) with two humanoid trackers (AGILE, SONIC). We additionally evaluate FLUX~\cite{gong2026flux} and SFM-NMPC~\cite{trepella2026sfmnmpc}, adapted to G1 through SONIC, on both suites. Mixed-scene comparisons also include AGILE+ORCA and SONIC+Social Force. Baseline inputs, speed limits, and adaptation settings are specified in Supp.~\ref{sec:supp_baselines}. Notably, Linear serves as an unreactive direct-path baseline. Learned variants report mean $\pm$ sample SD across five independent training seeds (120 crowd or 50 mixed episodes).

\paragraph{Metrics and execution.}
We report goal completion rate, fall count, and contact events ($\geq10$\,N peak force, combining human and obstacle collisions in mixed scenes per 10-task suite). Traversal times average successful runs across seeds. Simulation decisions occur every 0.2\,s of simulated time, with physics paused during planning; tracking and physics run at 50 and 500\,Hz. Hardware timing is described in Supp.~\ref{sec:supp_hardware}.

\subsection{Dynamic-Crowd Navigation}
\label{sec:exp_crowd}

Figure~\ref{fig:sim_real}(a) illustrates navigation through dynamic crowds; \cref{tab:crowd_results} compares complete systems and the three learned variants on this suite.

\paragraph{Comparison with command-based systems.}
STREAM-Nav completes 118/120 episodes (98.33\%), with two falls and no timeouts. Its mean human-contact count is 50.8\% lower than AGILE+ORCA, the baseline with the fewest contacts, which completes 22/24 tasks. Every STREAM-Nav seed records fewer contacts than all twelve evaluated baselines. FLUX reaches 23/24 goals with 118 contacts. SFM-NMPC reaches 5/24 goals with 473 contacts and 16 timeouts. Completion times reflect different successful subsets.

\paragraph{Route conditioning.}
We remove the Coarse-route input to Guided while retaining its robot, crowd, and goal observations. Restoring this explicit route condition increases task completion from 113/120 to 117/120, reduces mean human contacts by 25.9\%, and shortens arrival time. These results demonstrate the benefit of conditioning short-horizon whole-body generation on the proposed long-horizon route.

\paragraph{Reinforcement Learning Fine-Tuning.}
Starting from Full SL, RL reduces mean human contacts by a further 12.7\% and increases task completion from 117/120 to 118/120. Per-seed results and checkpoint-specific force diagnostics are provided in the supplement.

\begin{figure*}[t]
\centering
\includegraphics[width=0.94\textwidth]{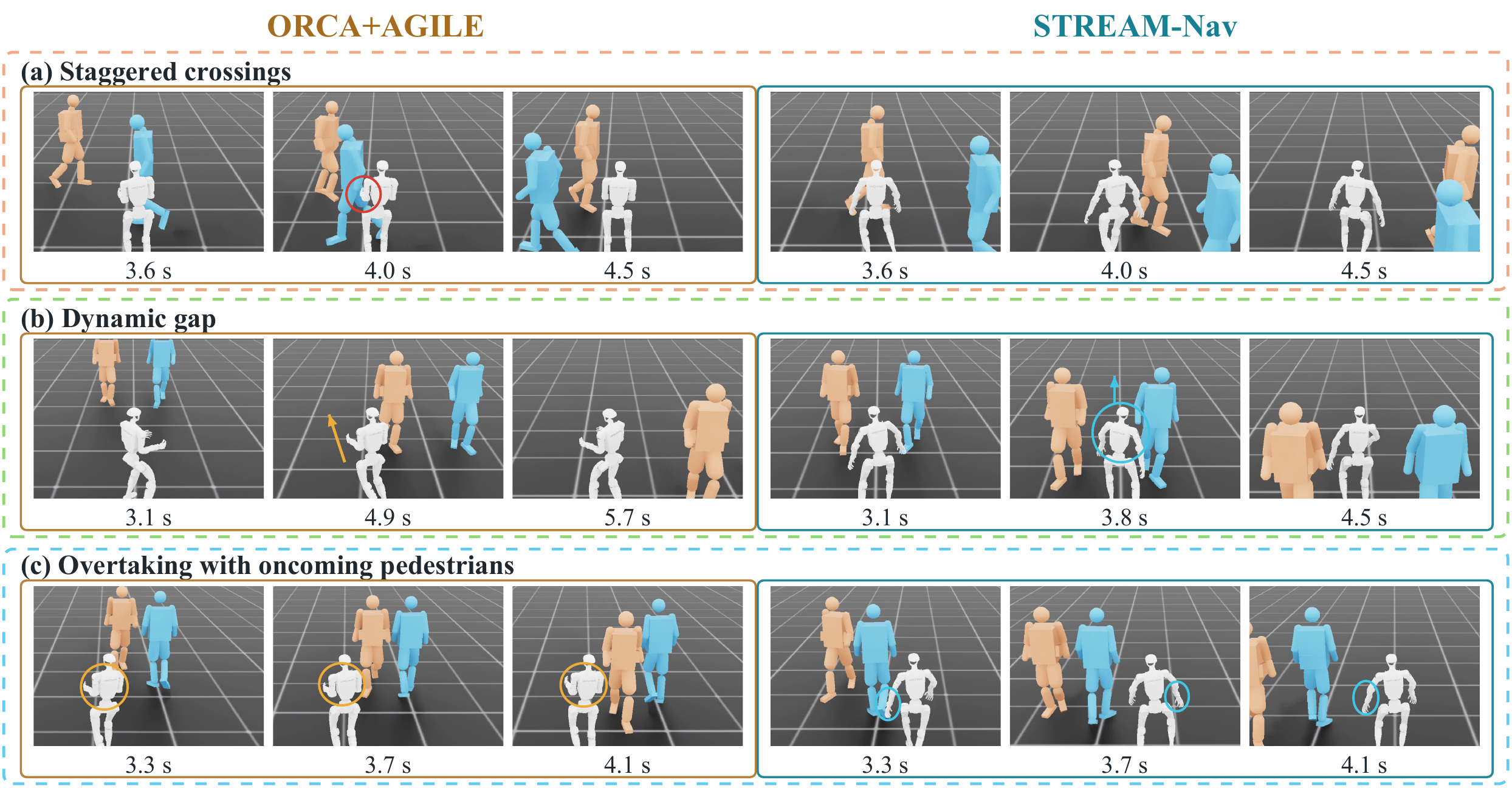}
\caption{\textbf{Command-based and whole-body navigation.} ORCA+AGILE (left) and STREAM-Nav (right). (a) Recorded wrist contact, with contact totals over six tasks. (b) Lateral detour versus central passage, marked by schematic arrows. (c) Arm posture across consecutive frames.}
\label{fig:interface_comparison}
\end{figure*}

\subsection{Static-Obstacle Adaptation}
\label{sec:exp_static}

We evaluate navigation in mixed scenes containing dynamic crowds and static obstacles (\cref{tab:static_results}). Both learned variants use the same obstacle-aware selector. Only the adapted variant trains CSA, while the Coarse backbone and the entire Guided model remain frozen.

\paragraph{Comparison with command-based baselines.}
AGILE+ORCA and SONIC+Social Force reach 8/10 and 9/10 goals, with 31 and 39 combined contacts. FLUX reaches 9/10 goals with 52 combined contacts, while SFM-NMPC reaches 3/10 with 88. STREAM-Nav completes all 50 episodes across five training seeds without falls or timeouts.

\begin{table}[!tb]
\centering
\footnotesize
\setlength{\tabcolsep}{1.2pt}
\caption{\textbf{Mixed crowd--obstacle navigation on 10 tasks.} Reporting, planner years, and $\dagger$ notation follow Table~\ref{tab:crowd_results}. Contacts combine robot--pedestrian and robot--static-obstacle events; parenthesized counts indicate baseline successes.}
\label{tab:static_results}
\begin{tabular*}{\columnwidth}{@{\extracolsep{\fill}}lcccc@{}}
\toprule
Method & \shortstack{Reached\,$\uparrow$\\(/10)} & Falls\,$\downarrow$ & Contacts\,$\downarrow$ & Time (s)\,$\downarrow$ \\
\midrule
AGILE+ORCA~\cite{vandenberg2011orca} & 8/10 & 2 & \textbf{31} & 44.8 (8) \\
SONIC+Social Force~\cite{helbing1995socialforce} & 9/10 & 1 & 39 & 20.6 (9) \\
SONIC+FLUX$^\dagger$~\cite{gong2026flux} & 9/10 & 1 & 52 & 20.5 (9) \\
\shortstack[l]{SONIC+SFM-NMPC$^\dagger$\\\cite{trepella2026sfmnmpc}} & 3/10 & 6 & 88 & 69.4 (3) \\
\midrule
Without CSA & $\mathbf{10.0 \pm 0.0}$ & 0 & $70.0\pm46.5$ & $23.8\pm5.2$ \\
\textbf{With CSA} & $\mathbf{10.0 \pm 0.0}$ & \textbf{0} & $35.8\pm24.6$ & $\mathbf{20.3\pm2.3}$ \\
\bottomrule
\end{tabular*}
\end{table}

\paragraph{Effect of CSA.}
CSA reduces mean combined contacts by $48.9\%$ (from $70.0\pm46.5$ to $35.8\pm24.6$) and mean arrival time by $14.9\%$ relative to the unadapted model. With the downstream selector and tracker held constant, these results confirm that modulating long-horizon routes with static geometry successfully propagates obstacle awareness to the frozen whole-body generator, significantly improving safety in cluttered spaces. Per-seed evaluations appear in Supp.~S2.3.

\subsection{Command-Based versus Whole-Body Navigation}
\label{sec:exp_interfaces}

We compare AGILE+ORCA (labeled ORCA+AGILE in \cref{fig:interface_comparison}) with a fixed STREAM-Nav checkpoint on six paired tasks per scenario. Both systems complete all 18 tasks without falling.

\paragraph{Staggered crossings.}
Pedestrians cross successively from opposite sides. STREAM-Nav reduces human-contact events from four to one across six tasks, a 75\% reduction. Figure~\ref{fig:interface_comparison}(a) shows a recorded wrist contact for AGILE+ORCA and the torso turning and arm retraction used by STREAM-Nav during passage.

\paragraph{Dynamic gaps.}
STREAM-Nav turns its body sideways to pass through the central opening between converging pedestrians, whereas AGILE+ORCA takes a lateral detour (\cref{fig:interface_comparison}(b)).

\paragraph{Overtaking with oncoming pedestrians.}
When overtaking amid oncoming traffic, STREAM-Nav maintains a continuous stride with natural, alternating arm swing. AGILE+ORCA keeps its arms largely fixed (\cref{fig:interface_comparison}(c)).

\subsection{Real-Robot Evaluation}
\label{sec:exp_real}

We deploy STREAM-Nav on a Unitree G1 in crowds with and without static obstacles (\cref{fig:sim_real}(c,d)). Pedestrians walk naturally across and toward the robot's heading at speeds of approximately 0.8--1.2\,m/s. The inputs are onboard LiDAR point clouds, aligned proprioception, and a global goal (Supp.~\ref{sec:supp_hardware}). A local RTX 4090 plans asynchronously while the 50\,Hz tracker executes the installed reference. Each update passes a handoff check. We use the handheld controller only to start the trial or trigger an emergency stop.

\nobalance

\section{Conclusion}
\label{sec:conclusion}
We presented STREAM-Nav, a two-stage conditional flow matching framework that uses long-horizon routes to guide short-horizon whole-body motion. Across five independent training seeds, STREAM-Nav completes 118/120 crowd-navigation tasks and reduces mean human contacts by 50.8\% relative to AGILE+ORCA. In mixed crowd--obstacle scenes, STREAM-Nav with CSA achieves 50/50 completions and reduces mean combined human and static-obstacle contacts by 48.9\% relative to the unadapted model. Unitree G1 deployments demonstrate navigation in both settings. Hardware navigation remains constrained by LiDAR coverage and observation age; future work will reduce planning latency, broaden 3D perception, and address non-planar terrain.

\paragraph{LLM usage statement.}
\label{sec:supp_llm}
ChatGPT/Codex assisted with consolidating author-provided material, language editing, reference metadata checks, editable figure layouts, schematic pose artwork, and \LaTeX{} preparation. It did not generate experimental results or fabricate references.
\clearpage
\nobalance
\begingroup
\small
\let\origbibitem\bibitem
\renewcommand{\bibitem}{\ifnum\value{NAT@ctr}=27\relax\balance\fi\origbibitem}
\bibliographystyle{ieeenat_fullname}
\bibliography{main}
\clearpage
\endgroup
\nobalance
\clearpage
\setcounter{section}{0}
\setcounter{table}{0}
\setcounter{equation}{0}
\setcounter{figure}{0}
\renewcommand{\theHsection}{supp.\arabic{section}}
\renewcommand{\theHtable}{supp.\arabic{table}}
\renewcommand{\theHequation}{supp.\arabic{equation}}
\renewcommand{\theHfigure}{supp.\arabic{figure}}
\makeatletter
\setlength{\@fptop}{0pt}
\setlength{\@dblfptop}{0pt}
\makeatother
\maketitlesupplementary
\renewcommand{\thesection}{S\arabic{section}}
\renewcommand{\thetable}{S\arabic{table}}
\renewcommand{\thefigure}{S\arabic{figure}}
\renewcommand{\theequation}{S\arabic{equation}}

\section{Additional Method Details}
\label{sec:supp-method}

\subsection{Observation and Target Construction}
\label{sec:supp_obs}
Sections~\ref{sec:representation}--\ref{sec:generation} define the observation and paired targets. We detail both representations below.

\paragraph{Robot proprioceptive state.}
The full proprioceptive observation $s_t \in \mathbb{R}^{203}$ concatenates states from three consecutive timestamps ($t, t-0.1\,\mathrm{s}, t-0.2\,\mathrm{s}$) with the planar unit goal direction:
\begin{equation}
s_t = \big[ \bar{s}_t, \, \bar{s}_{t-0.1}, \, \bar{s}_{t-0.2}, \, \hat{g}_t \big]^\top \in \mathbb{R}^{203},
\end{equation}
where $\hat{g}_t \in \mathbb{R}^2$ is the normalized unit vector pointing toward the target in the robot root frame. Each 67-dimensional instantaneous state $\bar{s}_t$ comprises:
\begin{enumerate}
    \item 29 joint positions $q \in \mathbb{R}^{29}$;
    \item 29 joint velocities $\dot{q} \in \mathbb{R}^{29}$;
    \item 3D gravity vector projected into the pelvis frame $g_{\mathrm{root}} \in \mathbb{R}^3$;
    \item 3D angular velocity $\omega_{\mathrm{root}} \in \mathbb{R}^3$;
    \item 3D root linear velocity $v_{\mathrm{root}} \in \mathbb{R}^3$.
\end{enumerate}
Global coordinates, goal distance, and elapsed/remaining episode times are strictly excluded from $s_t$ to ensure translation-invariant policy execution.

\paragraph{Local crowd tokenization.}
The local crowd is tokenized into $P_t \in \mathbb{R}^{64\times11}$. Each token corresponds to a pedestrian $i$ and contains:
\begin{equation}
\begin{aligned}
P_t^{(i)} = \big[ & \Delta p_{xy}^{(i)}, \, v_{xy}^{(i)}, \, r^{(i)}, \, \tau_{\mathrm{cpa}}^{(i)}, \\
& d_{\mathrm{cpa}}^{(i)}, \, v_{\mathrm{close}}^{(i)}, \, h^{(i)}, \, w^{(i)}, \, d^{(i)} \big],
\end{aligned}
\end{equation}
representing relative 2D position $\Delta p_{xy}$, relative 2D velocity $v_{xy}$, radial radius $r$, time-to-closest-point-of-approach $\tau_{\mathrm{cpa}}$, gap at closest approach $d_{\mathrm{cpa}}$, closing speed $v_{\mathrm{close}}$, and 3D bounding dimensions (height $h$, width $w$, depth $d$). The token set prioritizes up to 48 neighbors within $5\,\mathrm{m}$ and 16 risk-ranked pedestrians within $10\,\mathrm{m}$ based on closing velocity and predicted intrusion.

\paragraph{Supervised target pairing.}
For each start time $t$, the short target samples the references actually submitted to the tracker at $t,t+0.1,\ldots,t+1.1$\,s. Joint positions come from logged \texttt{reference.q}; reference velocities are computed by finite differences at 0.1\,s intervals. Submitted root orientations are expressed relative to the actual robot orientation at $t$. These samples concatenate the references that become active across subsequent replanning decisions, rather than the entire prediction generated at $t$. Windows remain within one task and one continuous trajectory segment; unsubmitted future references are not fabricated.

The long target is constructed from the actual root path of the same closed-loop continuation. Center-of-mass positions are reconstructed from recorded link poses and URDF link masses. We sample 16 nodes along planar arc length, using at most 6\,s of future execution and 3\,m of travel, and retain each node's orientation and arrival timestamp. Unavailable route labels are masked. The paired targets share their starting condition and rollout, while the realized long path incorporates later replanning, tracking deviations, and environmental responses.

\subsection{Data Generation and Training Details}
\label{sec:supp_teacher}
Each Transformer in Coarse and Guided has hidden dimension 256, 6 layers, and 8 attention heads. Coarse and Guided initial latents share fixed sampling seeds; repeated current-pose references provide coordinate anchoring.

\paragraph{Candidate residual optimization.}
Candidate whole-body seeds are refined using bounded joint optimization. Let $a_{\mathrm{seed}}$ denote an initial kinematic seed. We optimize a residual $\Delta a$ bounded by $\|\Delta a\|_\infty \leq 0.15\,\mathrm{rad}$ to minimize:
\begin{equation}
\mathcal{L}_{\mathrm{opt}} = \mathcal{L}_{\mathrm{track}}(a_{\mathrm{seed}} + \Delta a) + 0.5 \mathcal{L}_{\mathrm{self\_coll}} + 1.2 \mathcal{L}_{\mathrm{crowd\_clear}},
\end{equation}
where $\mathcal{L}_{\mathrm{self\_coll}}$ penalizes inter-link bounding sphere penetrations, and $\mathcal{L}_{\mathrm{crowd\_clear}}$ penalizes proximity to reactive pedestrian cylinders within a $1.2\,\mathrm{m}$ envelope.

\paragraph{Data admission criterion.}
A recorded rollout is admitted into the training dataset only if:
\begin{enumerate}
    \item The robot reaches the goal threshold ($\leq 0.4\,\mathrm{m}$) within the 120\,s time limit without falling;
    \item Forward-kinematics checks confirm zero body self-collisions;
    \item Peak physical contact force between the robot and any pedestrian remains strictly below $10\,\mathrm{N}$ throughout the episode.
\end{enumerate}

\paragraph{Guided loss weights.}
Let $e^{g,\mathrm{short}}_{j,d}$ denote normalized endpoint error at short-reference frame $j$ and coordinate $d$. The short-reference loss is
\begin{equation}
L_{\mathrm{short}}^g=
\frac{1}{14}\sum_{j=0}^{11}a_j
\left(\frac{1}{64}\sum_{d=1}^{64}(e^{g,\mathrm{short}}_{j,d})^2\right),
\end{equation}
where $a_0=a_1=2$ and $a_j=1$ for $j=2,\ldots,11$. These weights act directly on framewise squared errors.

Let $\hat q_{j,d}$ and $q^*_{j,d}$ be predicted and target joint positions after denormalization. Define $\Delta q_{j,d}=q_{j+1,d}-q_{j,d}$. Joint-increment matching uses
\begin{equation}
L_{\mathrm{inc}}=\frac{1}{11\cdot29}
\sum_{j=0}^{10}\sum_{d=1}^{29}
\left(\frac{\Delta\hat q_{j,d}-\Delta q^*_{j,d}}{s_d}\right)^2,
\end{equation}
where $s_d=\max(\frac{1}{12}\sum_{j=0}^{11}\sigma^{\mathrm{train}}_{j,d},0.05)$ is the per-joint scale obtained from the target normalization statistics. Its coefficient is 0.3. The loss matches changes in reference joint positions across adjacent frames.

\subsection{Candidate-Set Reinforcement Learning Details}
\label{sec:supp_rl}
Let $Z_t$ collect the recorded stochastic transitions of all $K=16$ candidates, with initial Gaussian latents $x_0 \sim \mathcal{N}(0, I)$. The conditional chain log-likelihood is:
\begin{equation}
\begin{aligned}
&\log\pi_\theta(Z_t\mid o_t,x_0)\\
&\quad=\sum_{k=1}^{16}\sum_{j=0}^{11}\Big[
\log p_{\theta_c}(x_{j+1}^{c,k}\mid x_j^{c,k},o_t)\\
&\qquad\qquad+\log p_{\theta_g}(x_{j+1}^{g,k}\mid x_j^{g,k},o_t,\ell_t^{c,k})\Big].
\end{aligned}
\end{equation}
Guided likelihoods are evaluated using the recorded Coarse routes $\ell_t^{c,k}$ generated at step $t$.

\paragraph{Advantage normalization and reward scaling.}
The undiscounted return-to-go is $G_t = \sum_{u=t}^{T-1} r_u$. We apply the fixed transformation $\tilde{G}_t = (G_t - 100) / 100$ to rescale the critic's regression targets. The critic $V_{\phi_{\mathrm{fit}}}$ minimizes the mean squared error against $\tilde G_t$. Advantages $\tilde G_t-V_{\phi_{\mathrm{fit}}}$ are standardized over the full collected batch before actor optimization.

\paragraph{Anchor loss and update acceptance.}
The anchor constrains Coarse endpoint predictions relative to the frozen supervised Coarse model. For a collected batch of $B$ decisions, $K=16$ candidates, and $\mathcal J=\{0,6,11\}$, define
\begin{equation}
\begin{aligned}
\Delta f_{bkj}={}&f_{\theta_c}(x_{b,j}^{c,k},j/12,o_b)\\
&-f_{\theta_{\mathrm{SL}}}(x_{b,j}^{c,k},j/12,o_b).
\end{aligned}
\end{equation}
Both models are evaluated on the same recorded chain states. Their outputs are normalized 976-dimensional endpoints containing both short-reference and long-route coordinates. We use
\begin{equation}
\begin{aligned}
L_{\mathrm{anchor}}&=
\frac{\sum_{b=1}^{B}\sum_{k=1}^{K}\sum_{j\in\mathcal J}
\|\Delta f_{bkj}\|_2^2}{B K |\mathcal J|\,976},\\
L_{\mathrm{actor}}&=L_{\mathrm{PPO}}+1.0L_{\mathrm{anchor}},
\end{aligned}
\end{equation}
where $L_{\mathrm{PPO}}$ is the negative clipped surrogate. The critic is optimized separately.

For the joint chain log-ratio $\delta_b=\log\pi_\theta(Z_b)-\log\pi_{\mathrm{beh}}(Z_b)$, update acceptance uses
\begin{equation}
\widehat k_3=\frac{1}{B}\sum_{b=1}^{B}
\left[\exp(\delta_b)-1-\delta_b\right]\leq0.005.
\end{equation}
The check covers the complete collected batch. Seven backtracking scales, $1,1/2,1/4,1/8,1/16,1/32,1/64$, are tested against this criterion. This is an empirical batch-mean constraint on the joint sampling distribution.

\subsection{Static-Geometry Adaptation Details}
\label{sec:supp_static_details}
The Coarse-stage static-geometry adapter (CSA) receives at most four masked static-obstacle tokens, each with 11 coordinates encoding obstacle center, full dimensions, orientation, type, and presence in the robot-yaw frame.

\paragraph{Route-clearance supervision.}
We denormalize the predicted long route, extract the planar root positions at its 16 nodes, and subtract the first predicted root position. The resulting 15 segments are sampled by linear interpolation at fractions $\{0.25,0.5,0.75,1.0\}$, yielding at most 60 points. The initial route point is not sampled separately. A segment contributes only when both endpoints have valid recorded XY labels.

For each sampled point $p_i$, the disk clearance to the nearest valid obstacle is:
\begin{equation}
d_i = \min_{o \in \mathcal{O}} \left[ \operatorname{SDF}_o(p_i) - R \right], \qquad R = 0.35\,\mathrm{m}.
\end{equation}
We use the planar signed distance to an oriented rectangle for box obstacles and to a circular cross-section for cylinders. With safety margin $m = 0.08\,\mathrm{m}$, the pointwise quadratic penalty is:
\begin{equation}
\ell_i = \left[ \frac{\max(m - d_i, 0)}{R + m} \right]^2.
\end{equation}
Valid points receive equal weight, giving the window loss $L_{\mathrm{clear}} = \frac{\sum_{i=1}^{60} v_i \ell_i}{\max(\sum_{i=1}^{60} v_i, 1)}$.

This loss supervises a planar disk approximation of the root route. Articulated body geometry is evaluated separately during candidate selection.

\paragraph{Articulated obstacle collision checks.}
For candidate selection in mixed scenes, the selector evaluates 31 oriented bounding boxes (OBBs) representing the robot's physical links via forward kinematics over the initial $0.6\,\mathrm{s}$ reference window ($j = 0, \ldots, 5$). Let $B_{\mathrm{robot}}^{(m)}$ denote the $m$-th link box and $B_{\mathrm{obs}}^{(n)}$ denote a static box obstacle. Separation is verified using the Separating Axis Theorem (SAT) across the 15 candidate axes:
\begin{equation}
\begin{aligned}
d_{\mathrm{box}}(B_r, B_o) = \max_{u \in \mathcal{A}} \Big( & |p_{ro} \cdot u| - \sum_k r_r^{(k)} |u_r^{(k)} \cdot u| \\
& - \sum_l r_o^{(l)} |u_o^{(l)} \cdot u| \Big),
\end{aligned}
\end{equation}
where $\mathcal{A} = \{u_r^{(k)}\} \cup \{u_o^{(l)}\} \cup \{u_r^{(k)} \times u_o^{(l)}\}$. For cylindrical obstacles of radius $r_{\mathrm{cyl}}$ and height $h_{\mathrm{cyl}}$, we compute an analytic lower bound on separation using the support function $h_K(u) = \max_{x \in K} (x \cdot u)$:
\begin{equation}
d_{\mathrm{cyl}}(B_r, C) \geq \max_{\|u\|=1} \Big( p_{rc} \cdot u - h_{B_r}(u) - h_{C}(-u) \Big).
\end{equation}
The resulting geometric margins contribute to the body-clearance cost at the evaluated reference frames. These sampled checks do not certify collision-free continuous motion.

\section{Additional Experimental Protocols}
\label{sec:supp_experiments}

\subsection{Crowd Fields and Evaluation Records}
\label{sec:supp_crowd_fields}
\begin{figure*}[!t]
\centering
\includegraphics[width=0.88\textwidth]{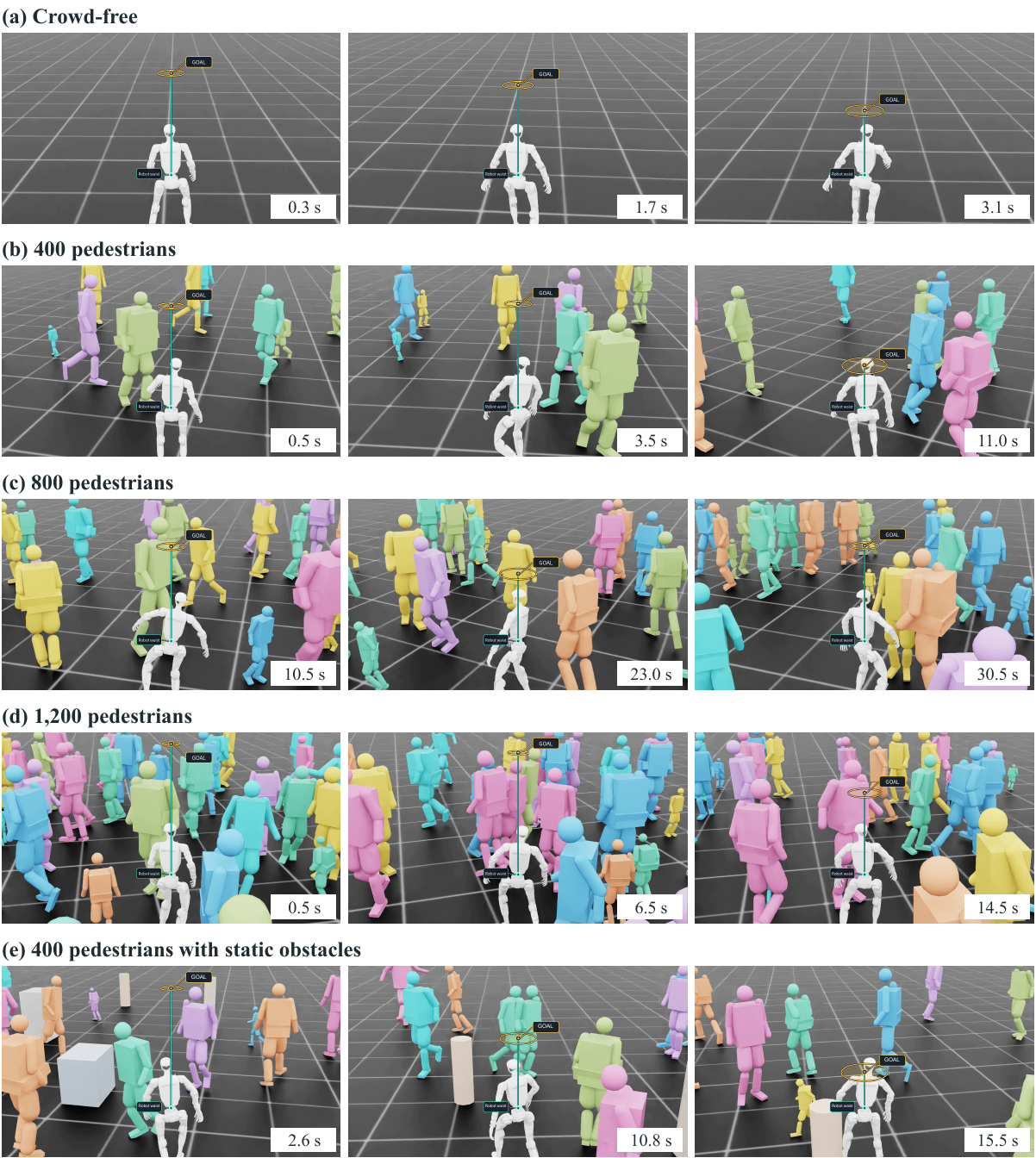}
\caption{\textbf{Evaluation scene categories.} Each row shows chronological simulation frames: (a) crowd-free, (b) 400 pedestrians, (c) 800 pedestrians, (d) 1,200 pedestrians, and (e) 400 pedestrians with static obstacles. The robot is white; timestamps show video playback time.}
\label{fig:scene_illustration}
\end{figure*}

The evaluation arena spans $58.50\,\mathrm{m} \times 34.79\,\mathrm{m}$ (total area $2035.2\,\mathrm{m}^2$). Figure~\ref{fig:scene_illustration} shows the four crowd populations and the mixed scene with static obstacles. The crowd suite consists of 24 distinct tasks:
\begin{itemize}
    \item 4 crowd-free baseline controls (different initial robot headings);
    \item 4 tasks with 400 pedestrians (mean global density $0.197\,\mathrm{ped/m^2}$);
    \item 8 tasks with 800 pedestrians (mean global density $0.393\,\mathrm{ped/m^2}$);
    \item 8 tasks with 1,200 pedestrians (mean global density $0.590\,\mathrm{ped/m^2}$).
\end{itemize}
Start-to-goal straight-line distance is set to nominal $14.0\,\mathrm{m}$ for crowd tasks and $12.0\,\mathrm{m}$ for mixed obstacle scenes, with a strict $120\,\mathrm{s}$ timeout. Global population defines the generated trajectory field; the local physics simulation window dynamically activates pedestrians within $7\,\mathrm{m}$ of the robot and deactivates them beyond $8\,\mathrm{m}$.

\paragraph{Simulation clock synchronization.}
PhysX advances at 500\,Hz and the tracker at 50\,Hz. High-level decisions occur every 0.2\,s of simulated time. Physics pauses during policy inference, so this schedule specifies the simulation control protocol rather than wall-clock planning throughput.

\subsection{Five-Seed Crowd-Navigation Evaluation}
\label{sec:supp_seeds}
Table~\ref{tab:seed_details} reports all 15 evaluations underlying the crowd statistics across five independent training seeds (denoted as Seeds 1--5). Each model is evaluated on the same 24 tasks and contact criterion. \texttt{sl\_null} removes the Coarse-route condition from Guided; \texttt{sl\_full} is the full supervised initialization; \texttt{SL+RL} corresponds to full STREAM-Nav.

For a per-seed metric $x_s$, we compute $\bar{x}=\frac{1}{5}\sum_{s=1}^{5}x_s$ and sample SD $\sqrt{\frac{1}{4}\sum_{s=1}^{5}(x_s-\bar{x})^2}$. Contact and failure counts cover all 24 tasks. Arrival time first averages successful episodes within each seed, then averages these five means equally. The supplied times have 0.01\,s precision. The 120 episodes per variant repeat a common task suite across trained models and are not 120 independent training runs.

\begin{table*}[!t]
\centering\small
\setlength{\tabcolsep}{7pt}
\caption{Crowd-navigation results for five independent training seeds. Each row reports outcomes and contact events (peak force $\geq 10$\,N) across 24 tasks for one seed. Arrival time is the mean over the episodes in which that model reached the goal.}
\label{tab:seed_details}
\begin{tabular}{@{}llrrrrrr@{}}
\toprule
Model & Training seed & Evaluated & Reached & Falls & Timeouts & Contacts & Time (s) \\
\midrule
SL w/o route condition & Seed 1 & 24/24 & 21 & 1 & 2 & 64 & 32.43 \\
 & Seed 2 & 24/24 & 23 & 1 & 0 & 40 & 32.57 \\
 & Seed 3 & 24/24 & 23 & 0 & 1 & 45 & 31.67 \\
 & Seed 4 & 24/24 & 23 & 1 & 0 & 37 & 31.21 \\
 & Seed 5 & 24/24 & 23 & 1 & 0 & 38 & 33.93 \\
\midrule
Full SL & Seed 1 & 24/24 & 22 & 2 & 0 & 47 & 25.68 \\
 & Seed 2 & 24/24 & 24 & 0 & 0 & 25 & 29.87 \\
 & Seed 3 & 24/24 & 24 & 0 & 0 & 37 & 30.24 \\
 & Seed 4 & 24/24 & 23 & 1 & 0 & 32 & 30.36 \\
 & Seed 5 & 24/24 & 24 & 0 & 0 & 25 & 28.84 \\
\midrule
SL + RL & Seed 1 & 24/24 & 23 & 1 & 0 & 43 & 28.77 \\
 & Seed 2 & 24/24 & 23 & 1 & 0 & 22 & 27.54 \\
 & Seed 3 & 24/24 & 24 & 0 & 0 & 32 & 30.82 \\
 & Seed 4 & 24/24 & 24 & 0 & 0 & 23 & 28.27 \\
 & Seed 5 & 24/24 & 24 & 0 & 0 & 25 & 28.11 \\
\bottomrule
\end{tabular}
\end{table*}

\subsection{Five-Seed CSA Evaluation}
\label{sec:supp_static_seeds}
The two mixed-scene variants use the same ten tasks and obstacle-aware selector for each training seed (Seeds 1--5). The unadapted model receives no CSA training. The adapted model trains only CSA with the supervised objective in Eq.~(\ref{eq:static_training}) of the main paper; the Coarse backbone and the complete Guided model remain frozen.

Table~\ref{tab:static_seed_details} gives all ten evaluation records across the five seeds. Combined contacts sum robot--human and robot--static-obstacle events. All runs complete ten tasks without falling or timing out, so arrival times use all ten episodes. Contact totals across five seeds are 350 without CSA and 179 with CSA (a $48.9\%$ reduction).

\begin{table*}[!t]
\centering\small
\setlength{\tabcolsep}{7pt}
\caption{CSA evaluation across five independent training seeds. For each seed, arrival time is the mean over all ten successful episodes. Contacts include robot--pedestrian and robot--static-obstacle events. Both variants use the same obstacle-aware selector.}
\label{tab:static_seed_details}
\begin{tabular}{@{}llrrrrr@{}}
\toprule
Model & Training seed & Reached & Falls & Timeouts & Combined contacts & Time (s) \\
\midrule
Without CSA & Seed 1 & 10/10 & 0 & 0 & 70 & 25.12 \\
 & Seed 2 & 10/10 & 0 & 0 & 119 & 29.99 \\
 & Seed 3 & 10/10 & 0 & 0 & 25 & 19.49 \\
 & Seed 4 & 10/10 & 0 & 0 & 114 & 26.97 \\
 & Seed 5 & 10/10 & 0 & 0 & 22 & 17.41 \\
\midrule
With CSA & Seed 1 & 10/10 & 0 & 0 & 13 & 18.37 \\
 & Seed 2 & 10/10 & 0 & 0 & 61 & 22.98 \\
 & Seed 3 & 10/10 & 0 & 0 & 64 & 22.63 \\
 & Seed 4 & 10/10 & 0 & 0 & 19 & 18.28 \\
 & Seed 5 & 10/10 & 0 & 0 & 22 & 19.04 \\
\bottomrule
\end{tabular}
\end{table*}

\subsection{Command-Based System Implementations}
\label{sec:supp_baselines}
Linear and ORCA use fixed CrowdNav/RVO2 implementations. DR-MPC uses an external repository with a frozen checkpoint. People as Planner is a local port of the official scoring and control logic, and Social Force is an established social-force implementation. AGILE and SONIC serve as the low-level trackers; DR-MPC retains unicycle base commands.

For the crowd-navigation benchmark, each of the five planners is evaluated with both AGILE and SONIC across the 24 tasks. For the mixed-scene benchmark, representative systems (AGILE+ORCA and SONIC+Social Force) are evaluated across all ten mixed tasks. In mixed scenes, static obstacles are incorporated into each planner's obstacle model: ORCA treats static obstacles as fixed linear constraint boundaries with nominal robot-disk clearance, while Social Force introduces repulsive force potentials centered on static geometry with equivalent safety margins. Both command-based systems execute under the same 120\,s task limit and termination criteria as STREAM-Nav.

\paragraph{FLUX and SFM-NMPC adaptations.}
We evaluate the official FLUX policy and SFM-NMPC solver on G1 through the frozen SONIC native velocity interface. Each fixed baseline runs once on each of the 24 crowd tasks and 10 mixed tasks. These are G1 adaptations, not reproductions of the authors' original robot platforms. Their sensor access and native speed limits differ. Parameters remain fixed during evaluation on the recorded scenario set.

FLUX uses rendered RGB-D from a torso-mounted $640\times360$ camera and a camera-relative goal, without privileged pedestrian or static-object states. Eight observations are spaced by 0.2\,s. The official \texttt{flux\_v1} checkpoint generates 16 candidates with five generation steps. Its MPC uses a 15-step horizon at 0.1\,s, a desired/maximum speed of 0.5\,m/s, and a maximum angular rate of 0.5\,rad/s.

SFM-NMPC receives the current privileged planar positions and velocities of the three nearest pedestrians. The tested \texttt{social\_defaults} configuration is an adaptation rather than an author-validated paper preset. The native solver uses an 18-step horizon and at most 40 iterations; desired/maximum forward speed is 0.6\,m/s, minimum speed is $-0.2$\,m/s, and maximum angular rate is 1.4\,rad/s. Proxemics, social-work, angle, path-alignment, and path-following critics are enabled; the crossing critic and the separate \texttt{use\_collision\_detection} switch are disabled. In mixed scenes, known static geometry forms a $6\times6$\,m local costmap at 0.05\,m resolution with 0.35\,m footprint inflation. A visibility route uses a 0.45\,m margin and 0.05\,m sampling. Crowd-only tasks use an empty static costmap and a direct goal route.

The adaptations retain their recorded goal, fall, and timeout outcomes, including all contacts from unsuccessful episodes. FLUX records 49 human and three static-object contacts in mixed scenes; SFM-NMPC records 85 and three. SFM-NMPC times out in 16 crowd tasks and one mixed task; FLUX has no timeouts. Mean arrival times use each method's successful subset and therefore do not establish a paired speed comparison. Planning pauses physics at 5\,Hz of simulation time, with 50\,Hz tracking and 500\,Hz physics.

\subsection{Measurement Rules}
For all systems, goal completion uses the recorded \texttt{goal\_reached} terminal state ($\|p_{\mathrm{root}} - p_{\mathrm{goal}}\|_2 \leq 0.4\,\mathrm{m}$); falls follow the threshold on pelvis pitch/roll tilt ($> 45^\circ$) or height drops ($< 0.45\,\mathrm{m}$). For each pedestrian or static obstacle, we group consecutive positive-force samples from contact with the robot whenever the gap between samples is at most 100\,ms. We count each group once if its peak force reaches 10\,N. In mixed scenes, the combined count sums pedestrian and static-obstacle events.

\subsection{Execution Consistency}
\label{sec:supp_execution}
\label{sec:exp_execution}

We measure execution consistency using recorded simulations from two earlier supervised models. These recordings cover 24 crowd tasks with the supervised crowd checkpoint and 10 mixed tasks with the V2 obstacle-adapted checkpoint. At each control tick, we align the measured state immediately before control with the reference submitted at the same timestamp. Omitting the first tick of each episode leaves 47,589 aligned samples.

Table~\ref{tab:tracking_rmse} reports joint and orientation tracking errors pooled over aligned samples. For route consistency, we compare the measured planar root position with the selected route in world coordinates until the next replan or episode termination, at most 0.2\,s after each decision. Root-position RMSE over these prefixes is 2.31\,cm in crowds and 2.42\,cm in mixed scenes.

\begin{table}[t]
\centering
\small
\setlength{\tabcolsep}{3pt}
\caption{Simulation RMSE for the supervised crowd model and the earlier V2 obstacle-adapted model. Root XY error covers the executed route prefix (up to 0.2\,s).}
\label{tab:tracking_rmse}
\begin{tabular*}{\columnwidth}{@{\extracolsep{\fill}}lcc@{}}
\toprule
Metric & Crowds & Mixed scenes \\
\midrule
Episodes & 24 & 10 \\
Aligned control ticks & 34,581 & 13,008 \\
\midrule
Joint position $q$ (rad) & 0.0635 & 0.0738 \\
Joint velocity $\dot{q}$ (rad/s) & 1.0115 & 1.1071 \\
Root orientation (rad) & 0.0596 & 0.0709 \\
Root XY prefix error (cm) & 2.31 & 2.42 \\
\bottomrule
\end{tabular*}
\end{table}

\subsection{Additional Training-Stage Diagnostics}
Table~\ref{tab:crowd_refinement} compares the full SL and SL~+~RL checkpoints for Seed~5 in Table~\ref{tab:seed_details} on the same 24 crowd tasks. Both record 25 human-contact events. Across these tasks, the time integral of the global maximum contact force above the 10\,N threshold decreases from 683.59 to 559.57\,N\,s after RL fine-tuning (18.1\%).

\par\medskip\noindent\begin{minipage}{\columnwidth}
\centering
\small
\setlength{\tabcolsep}{3pt}
\captionsetup{hypcap=false}
\captionof{table}{Force-integral diagnostics for the paired Seed~5 checkpoints across 24 crowd tasks.}
\label{tab:crowd_refinement}
\begin{tabular*}{\linewidth}{@{\extracolsep{\fill}}lr@{}}
\toprule
Diagnostic & Value \\
\midrule
Initialization force integral (N\,s) & 683.588 \\
STREAM-Nav force integral (N\,s) & 559.569 \\
Tasks with lower / higher / unchanged integral & 4 / 1 / 19 \\
\bottomrule
\end{tabular*}
\end{minipage}\par\medskip

\subsection{Hardware Implementation}
\label{sec:supp_hardware}
\paragraph{Ethics review and participant consent.}
We treated the hardware trials as an evaluation of the robot's navigation performance and therefore did not submit the protocol to an institutional review board or equivalent body. Before the trials, participants gave verbal consent to take part and to be recorded. Their consent also covered the use of face-blurred images in the paper and face-blurred footage in the supplementary video.

\paragraph{LiDAR representation and input replacement.}
Three consecutive MID360 scans, acquired at approximately $t-0.2$, $t-0.1$, and $t$ seconds, are transformed into the current body frame using calibrated extrinsics, body poses, and odometry. Sensor-centered range cropping and fixed angular masks remove out-of-range returns and reflections from the robot's head frame. Each scan is rasterized into an $80\times80$ bird's-eye-view grid with 0.2\,m cells and three channels: clipped and normalized log point count, maximum normalized height, and valid-return presence. Stacking the three grids produces a $9\times80\times80$ tensor. The $16\times16$\,m array footprint is distinct from the effective sensing coverage after cropping and masking; a cell without returns is not labeled as free space.

Coarse and Guided use separate LiDAR encoders, each producing 64 environment tokens that replace those encoded from the privileged $64\times11$ pedestrian input. Each generator concatenates these tokens with three robot-state history tokens and one goal token; Guided additionally receives the 16 Coarse route tokens. The hardware policy uses no privileged pedestrian tokens and requires no intermediate detection of 64 pedestrians.

\paragraph{Runtime.}
A local workstation with an RTX 4090 runs Coarse, Guided, and candidate selection across 16 pairs. The frozen SONIC tracker runs on the CPU via C++ ONNX Runtime 1.22.1 at 50\,Hz. Unitree SDK2 publishes motor commands at 500\,Hz over native Ethernet.

\paragraph{Asynchronous planning and reference handoff.}
The runtime permits at most one planning task in flight. While inference runs, the 50\,Hz tracker follows the installed reference and the 500\,Hz command-publishing loop runs independently. A new result is screened together with a transition to a future handoff time; the previous reference remains active until that handoff.

If the planned handoff is missed, the runtime postpones it and rechecks the transition and candidate once, provided sufficient prediction horizon remains.

The result is rejected if this second handoff is missed, the remaining horizon is insufficient, the goal or coordinate origin has changed, or the installed-reference version is no longer valid. The previous reference is executed only over its checked remainder, followed by a predefined braking or holding segment.

Postponed screening reuses the original candidates and observations. The reference-update interval measures the time between consecutive reference activations, whereas observation age measures the delay from the observation timestamp to the corresponding reference activation. These quantities distinguish update frequency from the freshness of the information used to plan.

\begin{figure*}[!b]
\centering
\includegraphics[width=0.88\textwidth]{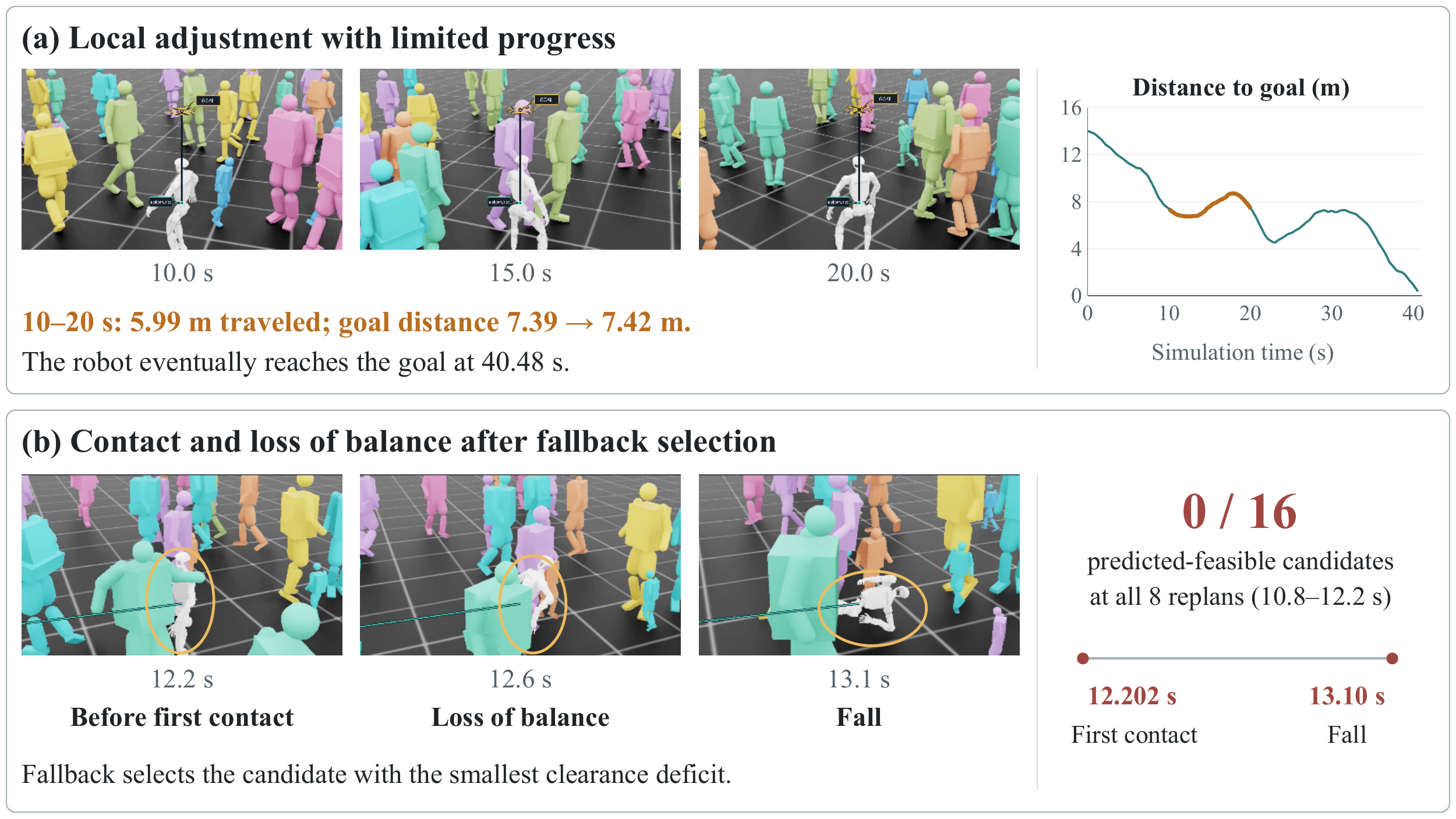}
\caption{\textbf{Qualitative limitations and failure cases.} (a) Repeated local adjustments produce little net goal progress during 10--20\,s, although the episode eventually succeeds. The orange curve marks this interval. (b) Fallback execution is followed by pedestrian contact and a fall. Yellow ellipses locate the robot; the 12.2\,s frame precedes the first logged contact at 12.202\,s. All timestamps denote simulation time.}
\label{fig:failure_cases}
\end{figure*}

\subsection{Structured Interaction Evaluation}
\label{sec:supp_interfaces}
The structured benchmark in Sec.~\ref{sec:exp_interfaces} evaluates six paired configurations per family across three scenarios. We use one fixed crowd-navigation STREAM-Nav checkpoint (trained with Seed~1) throughout all 18 tasks. Each pair starts from the same configuration; pedestrian trajectories subsequently respond to the robot through Env-HRI. This benchmark is separate from the five-training-seed evaluation in Table~\ref{tab:seed_details}.

Table~\ref{tab:interface_results} reports the complete benchmark, including configurations absent from the illustrative videos. Both systems reach every goal without falling or timing out. As summarized in Table~\ref{tab:interface_results}, STREAM-Nav reduces contacts from 4 to 1 in staggered crossings and achieves comparable arrival times while producing natural, active arm retraction.

\par\medskip\noindent\begin{minipage}{\columnwidth}
\centering\small
\setlength{\tabcolsep}{3pt}
\captionsetup{hypcap=false}
\captionof{table}{Complete structured-interaction results. Each entry lists AGILE+ORCA / STREAM-Nav. Both systems complete all six tasks in each row. Time is the mean arrival time in seconds.}
\label{tab:interface_results}
\begin{tabular*}{\linewidth}{@{\extracolsep{\fill}}lrr@{}}
\toprule
Scenario & Human contacts & Time (s) \\
\midrule
Staggered crossings & 4 / 1 & 11.34 / 10.65 \\
Dynamic gaps & 0 / 1 & 11.17 / 10.89 \\
Overtaking / oncoming & 0 / 0 & 11.05 / 10.91 \\
\bottomrule
\end{tabular*}
\end{minipage}\par\medskip

\subsection{Limitations and Failure Analysis}
\label{sec:supp_failures}
Figure~\ref{fig:failure_cases} presents two recorded 800-pedestrian episodes using the same STREAM-Nav checkpoint: one illustrates reduced local efficiency, and the other ends in a fall.

\paragraph{Local adjustment with limited progress.}
The robot repeatedly adjusts its motion while making little progress toward the goal (Fig.~\ref{fig:failure_cases}(a)). From 10 to 20\,s, it travels 5.99\,m, yet its distance to the goal increases from 7.39 to 7.42\,m. The robot ultimately reaches the goal at 40.48\,s without falling. This episode illustrates a limitation in traversal efficiency: continued motion and repeated replanning do not ensure sustained goal-directed progress.

\paragraph{Contact and loss of balance after fallback selection.}
In Fig.~\ref{fig:failure_cases}(b), none of the 16 generated candidates passes the predicted feasibility check at any of eight consecutive replans between 10.8 and 12.2\,s. The fallback selects the candidate with the smallest normalized clearance deficit, breaking ties by cost. Robot--pedestrian contact is first recorded at 12.202\,s, followed by loss of balance and fall termination at 13.10\,s. This case exposes the risk of continuing with a least-violating candidate when the sampled set contains no predicted-feasible action.

\FloatBarrier

\end{document}